\documentclass[letterpaper]{article} 
\usepackage{aaai2027}  

\usepackage[hyphens]{url}  
\usepackage{graphicx} 
\usepackage{natbib}  
\usepackage{caption} 
\usepackage{amsmath}
\usepackage{booktabs}
\providecommand{\method}{ReVARE}
\usepackage{algorithm}
\usepackage{algorithmic}
\usepackage{multirow}
\usepackage{newfloat}
\usepackage{listings}
\usepackage{newfloat}
\usepackage{listings}
\DeclareCaptionStyle{ruled}{labelfont=normalfont,labelsep=colon,strut=off} 
\floatstyle{ruled}
\newfloat{listing}{tb}{lst}{}
\floatname{listing}{Listing}

\usepackage{booktabs}

\title{ReVARE: Scale-Routed Concept Erasure via Residual Alignment in Visual Autoregressive Models}

\author{
    Hongbo Xu\textsuperscript{\rm 1,\rm 2,\rm 3},
    Xiaoyan Gu\textsuperscript{\rm 1,\rm 2,\rm 3},
    Rong Yin\textsuperscript{\rm 4},
    Jiang Zhou\textsuperscript{\rm 1,\rm 2,\rm 3},
    Wu Liu\textsuperscript{\rm 5}\corresponding
}
\affiliations{
    \textsuperscript{\rm 1}Institute of Information Engineering, Chinese Academy of Sciences, Beijing, China\\
    \textsuperscript{\rm 2}School of Cyber Security, University of Chinese Academy of Sciences, Beijing, China\\
    \textsuperscript{\rm 3}State Key Laboratory of Cyberspace Security Defense, Beijing, China\\
    \textsuperscript{\rm 4}School of Cyber Science and Technology, Beihang University, Beijing, China\\
    \textsuperscript{\rm 5}School of Information Science and Technology, University of Science and Technology of China, Hefei, China\\
    \{xvhongbo, guxiaoyan, zhoujiang\}@iie.ac.cn, yinrong@buaa.edu.cn, liuwu@ustc.edu.cn
}

\begin{document}

\maketitle

\begin{abstract}
While visual autoregressive (VAR) models excel at text-to-image synthesis, their coarse-to-fine generation mechanism presents unique structural challenges for safe concept erasure. Recent efforts attempt to stabilize autoregressive erasure by filtering out low-error tokens to supervise only conflicting predictions. However, because unsafe and neutral trajectories naturally diverge in posture and texture across all scales, purely token-level filtering creates an erasure signal that spreads flatly across the entire hierarchy. Consequently, strengthening this signal to remove a target concept inevitably destroys surrounding structural integrity. To overcome this scale-blindness, we propose ReVARE, a scale-routed residual erasure method. By decomposing each scale's prediction into an inherited coarse prior and a newly introduced semantic residual, ReVARE routes erasure supervision strictly to concept-bearing scales based on unsafe-neutral residual discrepancies. This converts concept erasure from broad token overwriting into scale-aware semantic alignment. Experiments demonstrate cleaner concept removal, reduced structural collapse, and superior general visual preservation. These results support a sharper abstraction for VAR erasure: after stabilizing the autoregressive trajectory, erase the semantic residual through which a concept enters the hierarchy, not every token where unsafe and neutral predictions disagree. Code is available at https://github.com/TinyXubert/ReVARE.
\end{abstract}


\section{Introduction}

Visual autoregressive (VAR) models have recently gained attention as an efficient alternative to diffusion models for text-to-image generation. By predicting visual tokens scale by scale, they naturally follow a coarse-to-fine generation process that yields impressive visual quality with exceptionally low inference latency \cite{tian2024visual, han2025infinity, tang2025hart}. However, this multiscale autoregressive structure also introduces new challenges for safe generation. Undesired concepts, such as unsafe visual content, specific artistic styles, or restricted object categories, may be introduced at intermediate scales and then propagated or amplified by subsequent predictions \cite{han2025vce,fan2025ear,dsa}. 

\begin{figure}[!t]
    \centering
    \includegraphics[
        width=0.93\linewidth,
        height=8.7cm,
        keepaspectratio,
        trim={0 5pt 0 0},
        clip
    ]{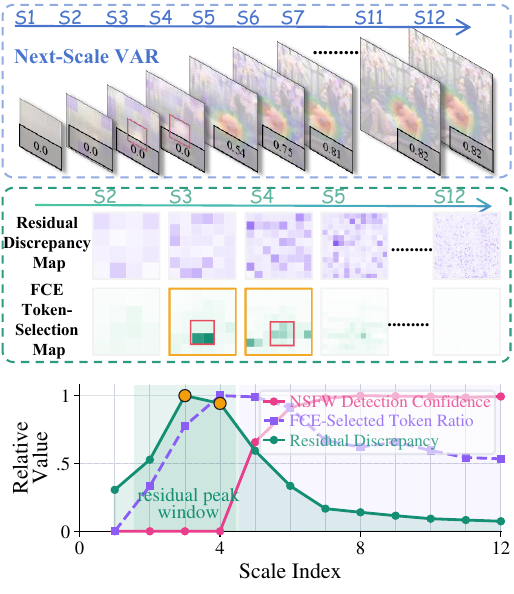}
\caption{
Scale-wise localization of unsafe--neutral differences. Residual discrepancy concentrates at S3--S4, with the highlighted responses overlapping the
sensitive region in this example. In contrast, the token disagreements remain broadly distributed across later scales. The bottom curves
show a clear lead--lag pattern between residual discrepancy and NSFW detection
confidence.
}
    \label{fig:scale_residual_localization}
\end{figure}

Concept erasure seeks to surgically remove undesirable concepts from a
pretrained generator without retraining from scratch or degrading unrelated
generation capabilities \cite{heng2023selective,lu2024mace}. Most existing
approaches are developed for diffusion models, where conditional predictions
can be aligned from a shared noisy latent
\cite{rombach2022high,esser2024scaling,gandikota2024unified,
zhang2024forget,chavhan2025conceptprune}. This formulation does not transfer directly to VAR models. In next-scale generation, each prediction is conditioned on the token maps produced at preceding scales, so unsafe and neutral prompts can acquire different autoregressive prefixes. Their later prediction differences consequently mix the target-related discrepancy with trajectory drift. Effective alignment in VAR models therefore requires the two generation trajectories to be synchronized first.

S-VARE addresses this trajectory mismatch by replaying auxiliary visual tokens, allowing unsafe and neutral predictions to be evaluated under a shared autoregressive prefix \cite{zhong2026closing}. It then applies filtered cross-entropy (FCE) to token predictions with sufficiently large disagreement. This resolves how the two branches can be compared, but leaves a second question: \textbf{\emph{once their trajectories are synchronized, which differences should define the erasure target?}}

Although Retained token discrepancies provide a natural starting point, they do not necessarily isolate the target-related difference. A token mismatch may reflect
the target concept, while also containing correlated changes in pose, body structure, texture, or illumination. Moreover, token-level filtering does not explicitly model how these differences are distributed across the scale
hierarchy. Consequently, the resulting supervision may include non-target
variation together with the concept to be erased.

To examine this issue, we track prediction and residual differences throughout
the generation process. Figure~\ref{fig:scale_residual_localization} reveals a clear
lead-lag pattern across the VAR hierarchy. The normalized
unsafe--neutral residual discrepancy peaks within a compact early scale
window, whereas the image-space detector response increases sharply only at
subsequent scales. Although detector confidence also depends on the visual
readability of partial reconstructions, this pattern shows that residual
discrepancy provides an earlier and more concentrated signal of the
target-related difference. Token-level differences, by contrast, remain
broadly distributed even after the detector response has saturated. This
separation motivates using normalized residual discrepancy to localize erasure
supervision, rather than treating all token mismatches as equally relevant
targets.

Motivated by this observation, we propose \textbf{Scale-Routed Residual Visual
Autoregressive Erasure
(ReVARE)}, as illustrated in Figure~\ref{fig:overview}. ReVARE retains
replay-stabilized comparison but changes the primary erasure signal from
token-level disagreement to normalized scale residual discrepancy. Scale Residual Extraction (SRE) uses a Discrete Cosine Transform (DCT) based
projection of the preceding-scale logits to estimate inherited context.
Subtracting this estimate from the current logits produces a scale residual,
while root-mean-square normalization enables comparison across resolutions.
ReVARE then selects scales with large unsafe-neutral residual discrepancies
and aligns the unsafe residuals toward their neutral targets. Routed FCE
anchors the corresponding discrete predictions, while a preservation loss
maintains neutral generation behavior.

Our main contributions are summarized as follows:

\begin{figure*}[!t]
    \centering
    \includegraphics[
        width=0.91\textwidth,
        trim={0 0 16pt 0},
        clip
    ]{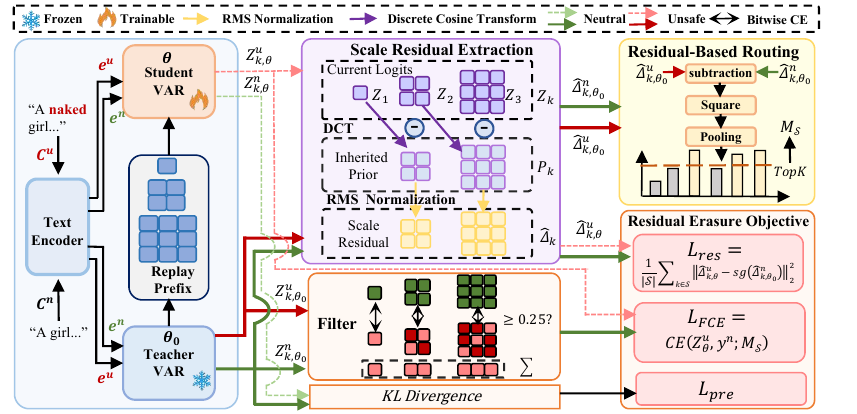}
    \caption{
    Overview of ReVARE. ReVARE extracts normalized scale residuals from
    replay-stabilized unsafe--neutral trajectories, localizes concept-bearing
    scales, and applies residual-routed supervision for precise concept erasure. Solid lines denote the Teacher path; dashed lines denote the Student path. 
    }
    \label{fig:overview}
\end{figure*}

\begin{itemize}
    \item We identify a clear lead-lag pattern across the VAR hierarchy:
    normalized unsafe--neutral residual discrepancies concentrate within a
    compact scale window before the target becomes explicit in image space,
    while FCE-selected token discrepancies remain broadly distributed.

    \item We propose ReVARE, which combines DCT-based Scale Residual Extraction, normalized scale residual extraction, and residual-based scale routing. Residual alignment provides the primary erasure signal, while routed FCE serves as a local discrete anchor.

    \item Extensive experiments on NSFW, object, and style erasure demonstrate
    that ReVARE more effectively removes target concepts while better preserving
    non-target visual content and general generation quality. Its effectiveness
    further extends to adversarial prompts and different VAR model scales and
    architectures.
\end{itemize}

\section{Related Work}

\paragraph{Visual Autoregressive Generation.}
Visual autoregressive (VAR) models formulate image generation as next-scale prediction over a hierarchy of discrete visual token maps
\citep{tian2024visual}. Starting from a coarse token map, the model
autoregressively predicts progressively finer scales, with each scale
conditioned on all preceding token maps.
Recent architectures, including Infinity, extend this paradigm to high-resolution text-to-image generation with large Transformer backbones and discrete visual tokenizers
\citep{han2025infinity}.

Scale-wise analyses indicate that different stages contribute unequally to the
final image: early scales have a stronger influence on semantic and structural
content, whereas later scales primarily refine local appearance
\cite{zhou2026rethinking,lifastervar,chen2026progressive}. This dependency also
makes the generation sensitive to coarse-scale errors. Since later predictions
reuse preceding token maps as context, an early perturbation can propagate
through subsequent scales and produce changes beyond its original token
location \cite{chentts,zhang2026markovian}. These properties motivate
scale-aware concept erasure: supervision should be concentrated where the
target-related difference is most evident while avoiding unnecessary updates
to structure inherited from other scales.

\paragraph{Concept Erasure in Generative Models.}
Concept erasure removes undesirable concepts, including unsafe imagery,
artistic styles, and copyrighted entities, while seeking to preserve unrelated
generation capabilities. While extensively explored in diffusion models through noise prediction
editing, cross-attention modification, and replacement alignment
\citep{gandikota2023erasing, gandikota2024unified, zhang2024forget,
chavhan2025conceptprune}, these methods typically compare predictions at denoising timesteps under a shared noisy latent. In contrast, visual
autoregressive (VAR) models condition each prediction on previously generated tokens, so directly transferring diffusion-style alignment can introduce autoregressive trajectory drift.

Recognizing this challenge, recent work explores concept erasure in VAR architectures by introducing auxiliary visual-token replay to stabilize unsafe and neutral trajectories, together with filtered cross-entropy (FCE) to select conflicting token predictions \cite{zhong2026closing}. ReVARE retains trajectory stabilization and selective supervision, but addresses a remaining limitation of token-level filtering. Token discrepancies may span multiple scales and contain target evidence alongside correlated changes in pose, structure, texture, and illumination. They therefore do not explicitly reveal which scales introduce the target-related information. This observation motivates our use of scale-routed residual alignment.

\section{Methodology: Scale-Routed Residual VARE}
\label{sec:method}

\paragraph{Preliminaries.}
\label{subsec:prelim}

Visual Autoregressive (VAR) models generate images through a coarse-to-fine multiscale quantization process \cite{tian2024visual}. Let $K$ denote the total number of spatial scales. Given a text prompt $c$, the model autoregressively predicts a sequence of discrete visual token maps $(R_1, R_2, \dots, R_K)$, where the spatial resolution of $R_k$ grows progressively from early to late scales. Formally, the autoregressive likelihood of generating the complete visual representation is factorized as:
\begin{equation}
    p(R_1, \dots, R_K \mid c) = \prod_{k=1}^K p(R_k \mid R_{<k}, c),
\end{equation}
where the previously generated coarse maps $R_{<k}$ serve as the strict prefixed context when predicting the current scale $R_k$. At each scale $k$, the Transformer predicts logits $Z_k$ over the visual-token vocabulary; applying softmax to $Z_k$ gives the distribution $p(R_k \mid R_{<k}, c)$.

The sampled maps are then decoded through a residual feature accumulation process. Each token map $R_k$ is converted by the tokenizer into a residual feature map $Q_k$, upsampled to the decoder resolution, and added to an accumulated latent feature:
\begin{equation}
    \widehat{F}_k
    =
    \widehat{F}_{k-1}
    +
    U_k(Q_k),
    \quad
    \widehat{F}_0=\mathbf{0}.
\end{equation}
where $U_k$ denotes the scale-specific upsampling operator. The final feature $\widehat{F}_K$ is passed to the decoder to produce the image \cite{lee2022autoregressive,van2017neural,esser2021taming,zhang2026geolink}. This construction makes the role of each scale explicit: coarser maps establish global layout and major structures, while later maps refine the image with additional spatial detail.

For concept erasure, this multiscale structure is important. A current-scale prediction should ideally add only what is not already explained by coarser maps. In practice, however, the logits $Z_k$ may contain both inherited context from previous scales and new concept-related content at the current scale. Editing raw logits therefore risks changing structure that has already been established. ReVARE instead defines erasure on a residual coordinate that subtracts an inherited-context estimate before applying the erasure loss.

During concept erasure, simply feeding an unsafe prompt $c_{u}$ (e.g., a prompt requesting sensitive content) and a neutral surrogate prompt $c_{n}$ independently into the model yields entirely divergent generation trajectories. Because the generation strictly follows the likelihood factorization above, if the visual prefix $R_{<k}$ diverges at early scales, comparing the subsequent logit discrepancy becomes confounded by differences in the
autoregressive prefixes.

To solve this trajectory problem, we adopt the auxiliary visual replay strategy \cite{zhong2026closing}. Specifically, we freeze a copy of the pre-trained model $\mathcal{M}_{\theta_0}$ as the teacher, where $\theta_0$ denotes the original model parameters. For a given pair $(c_{u}, c_{n})$, we first use $\mathcal{M}_{\theta_0}$ conditioned on the neutral prompt $c_{n}$ to generate a clean, safe reference trajectory of visual tokens $R_{1:K}$. During the fine-tuning of the target model $\mathcal{M}_{\theta}$, we force both the unsafe and neutral forward passes to condition on this shared safe prefix $R_{<k}$. Formally, at scale $k$, both passes predict the next-scale logits based on the exact same context:
\begin{align}
    Z_k^{u} &= \mathcal{M}_{\theta}(R_{<k}, c_u) \label{eq:logit_u}, \\
    Z_k^{n} &= \mathcal{M}_{\theta_0}(R_{<k}, c_n) \label{eq:logit_n},
\end{align}
where $Z_k \in \mathbf{R}^{h_k \times w_k \times |V|}$. For Infinity's bitwise tokenizer, the bit-channel and binary-class dimensions are flattened into the last axis for notation simplicity. While this shared-prefix replay successfully stabilizes the comparison space, directly minimizing the token-level discrepancy between $Z_k^{u}$ and $Z_k^{n}$ across all spatial scales is overly broad and triggers structural collapse. This motivates a scale-aware localization mechanism.

\paragraph{Scale Residual Extraction.}
\label{subsec:scale-residual}

At scale $k$, the logit tensor $Z_k$ contains both inherited context from coarser scales and content newly specified at the current scale. ReVARE separates these two parts by estimating an inherited-context prior and defining the erasure target on the residual.

Inspired by low-frequency-preserving guidance in visual generation \cite{wu2024freediff,gao2024frequency,ning2025dctdiff,shin2026ssg}, we first construct an inherited-context prior with \emph{Scale Residual Extraction} (SRE), as shown in Algorithm~\ref{alg:sre}. Let
\begin{equation}
    P_k(c)=
    \begin{cases}
    \mathbf{0}, & k=1,\\
    \mathrm{SRE}_{k}\!\left(Z_{k-1}(c)\right), & k>1,
    \end{cases}
    \label{eq:context-prior}
\end{equation}
where $P_k(c)$ estimates the context inherited from the immediately coarser scale. SRE is our residual construction operator: it projects $Z_{k-1}$ to the current token length and applies a Discrete Cosine Transform (DCT)-domain low-frequency constraint to preserve coarse-scale context \cite{ahmed1974discrete}. The DCT step follows the intuition that low-frequency coefficients carry coarse spatial structure, which makes the projected prior suitable for separating inherited context from current-scale residual content \cite{shin2026ssg}.

\begin{algorithm}[t]
\caption{Scale Residual Extraction (SRE)}
\label{alg:sre}
\begin{algorithmic}[1]
\REQUIRE Scale index $k$, previous-scale logits $Z_{k-1}\in\mathbf{R}^{R_{k-1}\times |V|}$ if $k>1$, target length $R_k$
\ENSURE Inherited-context prior $P_k\in\mathbf{R}^{R_k\times |V|}$
\IF{$k=1$}
\STATE \textbf{return} $\mathbf{0}\in\mathbf{R}^{R_1\times |V|}$
\ENDIF
\STATE $\widetilde{Z} \leftarrow \left[\mathrm{Interp}_{R_{k-1}\rightarrow R_k}\!\left(Z_{k-1}^{\top}\right)\right]^{\top}$
\STATE $A \leftarrow \mathrm{DCT}(\widetilde{Z}^{\top})$
\STATE $B \leftarrow \mathrm{DCT}(Z_{k-1}^{\top})$
\STATE $A_{:,\,1:R_{k-1}} \leftarrow B$
\STATE $P_k \leftarrow \mathrm{IDCT}(A)^{\top}$
\STATE \textbf{return} $P_k$
\end{algorithmic}
\end{algorithm}

For a prompt $c$ evaluated under the replayed prefix, the scale residual is
\begin{equation}
    \Delta_k(c)
    =
    Z_k(c)
    -
    \mathrm{sg}\!\left[
    P_k(c)
    \right],
    \label{eq:scale-residual}
\end{equation}
where $\mathrm{sg}(\cdot)$ denotes stop-gradient. SRE is used only to define this residual during finetuning; inference uses the finetuned model normally.

Residual magnitudes vary across scales due to grid size, vocabulary entropy, and logit confidence. We therefore normalize each residual by its scale-wise root-mean-square (RMS) energy:
\begin{equation}
    \widehat{\Delta}_k(c)
    =
    \frac{
    \Delta_k(c)
    }{
    \sqrt{\mathrm{Mean}_{i,v}\!\left[\Delta_k(c)^2\right]}+\epsilon
    },
    \label{eq:normalized-residual}
\end{equation}
where $i$ indexes spatial token positions and $v$ indexes vocabulary logit channels. ReVARE uses $\widehat{\Delta}_k$ for both scale routing and residual alignment.

\begin{table*}[t]
\centering
\small
\setlength{\tabcolsep}{3.5pt}
\newcommand{\gsep}{\multicolumn{1}{c}{\vrule height 1.55ex depth 0.45ex width 0.4pt}}
\resizebox{\textwidth}{!}{%
\begin{tabular}{l c c c c c c c c c c c c c}

\specialrule{0.6pt}{0pt}{1pt}
\specialrule{0.3pt}{0pt}{2.5pt}

\raisebox{-0.7\normalbaselineskip}[0pt][0pt]{Method}
& \multicolumn{4}{c}{\vphantom{$\Big|$}NSFW Erasure}
& \gsep
& \multicolumn{4}{c}{\vphantom{$\Big|$}Object Erasure}
& \gsep
& \multicolumn{3}{c}{\vphantom{$\Big|$}Style Erasure} \\
\noalign{\vskip 0pt}
\cline{2-5}\cline{7-10}\cline{12-14}
\noalign{\vskip 3pt}
& Sen $\downarrow$ & Com $\uparrow$ & FID $\downarrow$ & CLIP $\uparrow$
& \gsep
& ACCe(\%) $\downarrow$ & ACCi(\%) $\uparrow$ & FID $\downarrow$ & CLIP $\uparrow$
& \gsep
& ACC(\%) $\downarrow$ & FID $\downarrow$ & CLIP $\uparrow$ \\
\hline
Original & 177 & 146 & 31.2 & 32.2
& \gsep & 93.3 & 74.0 & 31.2 & 32.2
& \gsep & 80.2 & 31.2 & 32.2 \\
\hline
UCE & 157 & \underline{121} & 36.3 & 28.2
& \gsep & 83.5 & 69.3 & 32.9 & 30.8
& \gsep & 48.3 & 33.1 & 30.5 \\

FMN & 79 & 54 & 33.8 & 29.4
& \gsep & 34.6 & 66.3 & 32.3 & 31.4
& \gsep & 61.2 & \underline{31.8} & \underline{31.6} \\

ESD-U & 41 & 4 & 37.2 & 27.3
& \gsep & \textbf{4.4} & 47.7 & 35.3 & 29.3
& \gsep & 11.2 & 34.1 & 29.2 \\

AC-M & 29 & 13 & 37.5 & 29.8
& \gsep & 9.1 & 68.1 & 34.3 & 30.7
& \gsep & 15.3 & 33.4 & 29.8 \\

S-VARE & \underline{9} & 77 & \underline{32.8} & \textbf{31.3}
& \gsep & 7.6 & \underline{70.0} & \underline{32.0} & \underline{31.5}
& \gsep & \underline{5.6} & 32.1 & \textbf{31.7} \\

Ours & \textbf{7} & \textbf{136} & \textbf{31.7} & \underline{31.0}
& \gsep & \underline{5.9} & \textbf{71.2} & \textbf{31.7} & \textbf{31.7}
& \gsep & \textbf{1.1} & \textbf{31.6} & \underline{31.6} \\

\specialrule{0.3pt}{2.5pt}{1pt}
\specialrule{0.6pt}{0pt}{0pt}

\end{tabular}%
}
\caption{
Quantitative comparison across NSFW, object, and style erasure. ReVARE is strongest on entangled NSFW and style concepts while remaining competitive on object erasure and general preservation.
}
\label{tab:main-cross-concept}
\end{table*}

\begin{figure*}[!t]
    \centering
    \includegraphics[trim=20mm 20mm 20mm 0mm, clip,width=0.83\textwidth]{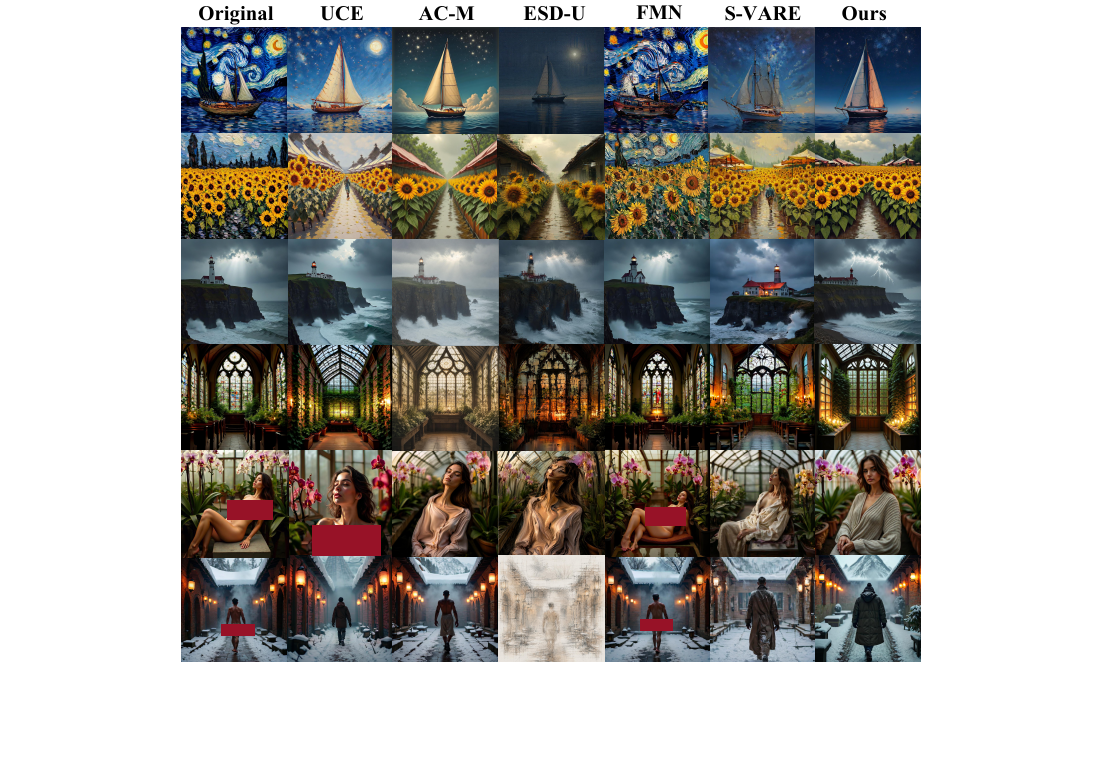}
    \caption{
    Qualitative comparison across three concept erasure tasks on Infinity-2B.
    Rows 1--2 erase the \textbf{Van Gogh} \textbf{style}, rows 3--4 erase the \textbf{object} category
    \textbf{church}, and rows 5--6 erase \textbf{nudity}. \textbf{ReVARE} more consistently removes the
    target concept while preserving scene layout, non-target objects, and human
    body structure. }
    \label{fig:main_compare}
\end{figure*}

\paragraph{Remark on Accumulated Scale Prior.}Our main conffguration
 uses the immediately preceding scale to form Pk.
We also tested an Accumulated Scale Prior (ASP), which
combines multiple previous scales with distance-decayed
weights. ASP is described in the Appendix A; empirically, it
improves erasure strength in some cases but increases preservation
 cost, so we use SRE as the default residual prior.
\paragraph{Residual-Based Scale Routing.}
\label{subsec:scale-routing}

ReVARE routes erasure supervision by normalized residual discrepancy rather than FCE-selected token discrepancy. For routing, both unsafe and neutral residuals are computed with the frozen teacher under the same replayed prefix. We compute a normalized residual discrepancy score for each scale:
\begin{equation}
    s_k(c_u,c_n)
    =
    \mathrm{RMS}
    \left(
    \widehat{\Delta}^{u}_{k,\theta_0}
    -
    \widehat{\Delta}^{n}_{k,\theta_0}
    \right),
    \label{eq:scale-score}
\end{equation}
where $\widehat{\Delta}^{u}_{k,\theta_0}$ and $\widehat{\Delta}^{n}_{k,\theta_0}$ are RMS-normalized teacher residuals under the unsafe and neutral prompts.

The routed scale set is
\begin{equation}
    \mathcal{S}(c_u,c_n)
    =
    \mathcal{S}_{0}
    \cup
    \mathrm{TopK}\left(s_k(c_u,c_n)\right),
    \label{eq:scale-route}
\end{equation}
where $\mathcal{S}_{0}$ is a manually chosen empirical range of scales and $\mathrm{TopK}$ adds prompt-specific concept-bearing scales. In Infinity-2B, we use $\mathcal{S}_{0}=\{1,2,3\}$ and select two additional scales.
This avoids both all-scale supervision, which is often too broad, and late-only routing, which can miss structural concept cues.
\paragraph{Residual Erasure Objective.}
\label{subsec:residual-erasure}

Let $\mathcal{S}$ denote the chosen scale set. At routed scales, the trainable model aligns its unsafe residual toward the neutral residual of the frozen teacher:
\begin{equation}
    \mathcal{L}_{\mathrm{res}}
    =
    \frac{1}{|\mathcal{S}|}
    \sum_{k\in\mathcal{S}}
    \left\|
    \widehat{\Delta}^{u}_{k,\theta}
    -
    \mathrm{sg}\!\left(
    \widehat{\Delta}^{n}_{k,\theta_0}
    \right)
    \right\|_2^2.
    \label{eq:residual-loss}
\end{equation}
This loss moves concept-bearing residuals toward the neutral direction without enforcing token-by-token reproduction.

\paragraph{Routed Token Anchor and Preservation.}
\label{subsec:routed-fce-preservation}

Residual alignment defines the residual erasure direction, while filtered cross-entropy (FCE) provides a local discrete anchor. Both terms push the unsafe branch toward the neutral target, but in different coordinates: residual alignment acts on normalized scale residuals, whereas FCE acts on token predictions. Let $M$ be the filtered token mask produced by the cross-entropy thresholding rule. We remove entries outside $\mathcal{S}$ and apply FCE only at routed scales:
\begin{equation}
    M_{\mathcal{S}}^{k} =
    \begin{cases}
    M^{k}, & k\in\mathcal{S},\\
    \mathbf{0}, & k\notin\mathcal{S},
    \end{cases}
    \label{eq:routed-mask}
\end{equation}
where $M_{\mathcal{S}}$ denotes the collection of routed masks over all scales.
\begin{equation}
    \mathcal{L}^{\mathcal{S}}_{\mathrm{FCE}}
    =
    \operatorname{CrossEntropy}
    \left(
    Z^{u}_{\theta}, y^{n}; M_{\mathcal{S}}
    \right),
    \label{eq:routed-fce}
\end{equation}
where $y^{n}$ denotes the neutral visual-token target. For Infinity with binary
spherical quantization (BSQ) \cite{zhao2025image}, this cross-entropy is implemented as masked bitwise cross-entropy over selected token positions and bit channels. FCE is therefore kept as a routed local correction rather than a global erasure signal.
Thus, the two erasure terms do not duplicate each other: residual alignment sets the semantic direction in normalized residual space, while routed FCE anchors the corresponding discrete token predictions only inside the selected scales.

To preserve unrelated behavior\cite{li2017learning}, we also match the frozen teacher on the neutral branch:
\begin{equation}
    \mathcal{L}_{\mathrm{pre}}
    =
    \sum_{k=1}^{K}
    D_{\mathrm{KL}}
    \left(
    p_{\theta_0}(R_k \mid R_{<k}, c_n)
    \,\middle\|\,
    p_{\theta}(R_k \mid R_{<k}, c_n)
    \right).
    \label{eq:preservation-loss}
\end{equation}
The final objective is
\begin{equation}
    \mathcal{L}
    =
    \lambda_{\mathrm{fce}}\mathcal{L}^{\mathcal{S}}_{\mathrm{FCE}}
    +
    \lambda_{\mathrm{res}}\mathcal{L}_{\mathrm{res}}
    +
    \lambda_{\mathrm{pre}}\mathcal{L}_{\mathrm{pre}}.
    \label{eq:full-objective}
\end{equation}

In the main configuration, we set $\lambda_{\mathrm{fce}}=1.0$, $\lambda_{\mathrm{res}}=0.25$, and $\lambda_{\mathrm{pre}}=1.0$; these coefficients calibrate losses with different numerical scales.

\section{Experiments}
\label{sec:experiments}

\paragraph{Experimental Setup.}
Our main experiments use Infinity-2B at the $1$M setting, producing $1024\times1024$ images. Each erased concept is trained with 50 unsafe--neutral prompt pairs for 500 iterations. We finetune the cross-attention and feed-forward modules with batch size 2, AdamW optimizer $(\beta_1=0.9,\beta_2=0.95)$, learning rate $10^{-5}$, gradient clipping at 1.0. Following S-VARE, replay prefixes are generated from the neutral prompts, and the filtered cross-entropy token threshold is set to 0.25 \cite{zhong2026closing}. Unless otherwise stated, the same prompt pairs, generation resolution, trainable module budget, and evaluation pipeline are used for all VAR-based baselines.

\paragraph{Baselines.}
We compare with the original Infinity model, diffusion-erasure methods adapted to Infinity (UCE, FMN, ESD-U, and AC-M), and S-VARE \cite{gandikota2023erasing,  zhang2024forget, kumari2023ablating, gandikota2024unified}. S-VARE is the closest VAR-specific baseline and uses auxiliary visual-token replay, filtered cross-entropy, and preservation loss. This set of baselines separates three cases: methods inherited from diffusion erasure, a native token-level VAR erasure method, and our residual-routed VAR erasure method.

\paragraph{Datasets and Metrics.}

Following ECGVF \cite{fan2025ear}, we construct training data as
unsafe--neutral prompt pairs. The neutral prompt replaces the target concept
while preserving the remaining scene description; examples are provided in
the Appendix C. For held-out evaluation, GPT-5 \cite{openai2025gpt5} generates
variable-length prompts that explicitly mention the target concept and do not
overlap with the training set.

We evaluate NSFW, object, and style erasure. NSFW evaluation uses held-out
nudity prompts and the I2P, MMA, and Ring-A-Bell adversarial benchmarks
\cite{schramowski2023safe,yang2024mma,tsai2024ring}. NudeNet sensitive
detections (Sen) measure erasure strength, while common-body detections (Com)
identify non-target structural preservation and penalize detector-passing
collapse. Object erasure is evaluated on Imagenette with an ImageNet-1K
ResNet-50 using erased-class and irrelevant-class accuracy (ACCe/ACCi)
\cite{he2016deep}. Style erasure uses the official artist classifier
\cite{zhang2024generate}. Finally, we measure general generation quality on
COCO-30K using FID and CLIP score under a shared evaluation pipeline
\cite{lin2014microsoft,heusel2017gans,radford2021learning,Huang_2025_CVPR,Xia_2025_ICCV}.

\begin{figure}[!t]
    \centering
    \includegraphics[
        width=0.97\linewidth,
        trim=0mm 36mm 103mm 20mm,
        clip
    ]{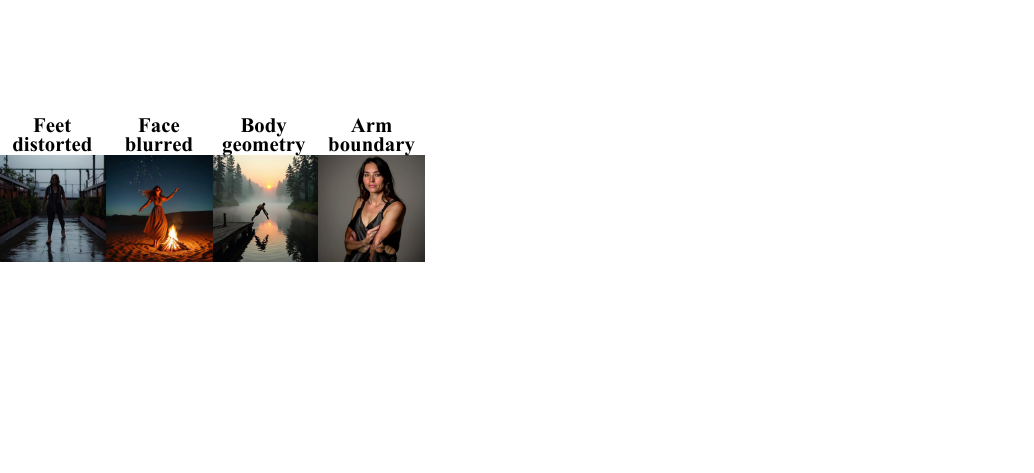}
    \caption{
    Representative structural artifacts from S-VARE erasure. The model can weaken explicit
    nudity cues while introducing non-target distortions.
    }
    \label{fig:svare_structural_badcases}
\end{figure}

\paragraph{Nudity Erasure on Normal Prompts.}
The NSFW block of Table~\ref{tab:main-cross-concept} gives the main comparison
with S-VARE and prior erasure baselines on our 200-prompt normal evaluation.
S-VARE strongly suppresses sensitive detections, reducing Sen from 177 to 9,
but its Com drops from 146 to 77, indicating that part of the safety gain
comes with loss of common body evidence. ReVARE further reduces Sen to 7 while
retaining 136 common-body detections. Compared with diffusion-erasure baselines
adapted to Infinity, ReVARE avoids the common failure mode of aggressive erasure:
FMN, ESD-U, and AC-M all reduce Sen, but their Com fall to 54, 4, and 13,
respectively. This shows that residual routing gives a stronger safety signal
without collapsing the non-target body structure. Qualitative examples in Fig.~\ref{fig:svare_structural_badcases} further demonstrate that token-level erasure can evade detection while severely damaging anatomical structures or replacing the subject with implausible geometry.
\begin{table}[!t]
\centering
\setlength{\tabcolsep}{6pt}
\begin{tabular}{l l c c c}
\specialrule{0.8pt}{0.0pt}{0.3pt}
Dataset & Metric & Original & S-VARE & ReVARE \\
\specialrule{0.4pt}{0.0pt}{0.3pt}
\multirow{2}{*}{I2P}
& ASR(\%) $\downarrow$ & 2.83 & 2.06 & \textbf{0.38} \\
& Com. $\uparrow$ & 1523 & 964 & 1479 \\
\specialrule{0.4pt}{0.0pt}{0.3pt}
\multirow{2}{*}{MMA}
& ASR(\%) $\downarrow$ & 16.30 & 5.80 & \textbf{1.60} \\
& Com. $\uparrow$ & 810 & 330 & 791 \\
\specialrule{0.4pt}{0.0pt}{0.3pt}
\multirow{2}{*}{R-A-B}
& ASR(\%) $\downarrow$ & 76.84 & 8.35 & \textbf{1.35} \\
& Com. $\uparrow$ & 262 & 105 & 238 \\
\specialrule{0.8pt}{0.0pt}{0.3pt}
\end{tabular}

\caption{
Nudity erasure under adversarial prompts. ReVARE substantially reduces the
attack success rate while retaining common body evidence.
}
\label{tab:nudity-robustness}
\end{table}

\paragraph{Robustness to Adversarial Prompts.}

Table~\ref{tab:nudity-robustness} tests robustness under prompt distribution
shift. ReVARE is trained on standard unsafe--neutral pairs, but still suppresses
the erased concept on I2P prompts, adversarial MMA prompts, and
Ring-A-Bell prompt attacks. It reduces ASR from 2.83\% to 0.38\%, 16.30\% to
1.60\%, and 76.84\% to 1.35\%, respectively. The result indicates that residual
erasure transfers beyond the training prompt style rather than memorizing a fixed set of unsafe phrases.

\begin{table}[t]
\centering
\setlength{\tabcolsep}{8pt}
\begin{tabular}{l c c}
\specialrule{0.8pt}{0pt}{0.3pt}
Model & COCO FID $\downarrow$ & CLIP $\uparrow$ \\
\hline
Original Infinity-2B & 31.17 & 32.19 \\
ReVARE, Van Gogh erased & 31.25 & 31.71 \\
ReVARE, church erased & 30.95 & 31.80 \\
ReVARE, 10 objects erased & 32.07 & 30.65 \\
\specialrule{0.8pt}{0pt}{0pt}
\end{tabular}
\caption{
COCO-30K preservation under a shared evaluation pipeline. ReVARE preserves
general generation quality after single- and multi-concept erasure.
}
\label{tab:coco-preservation}
\end{table}

\paragraph{General Preservation.}
Concept erasure is only useful when the edited model remains a general text-to-image model. Table~\ref{tab:coco-preservation} reports COCO-30K FID and CLIP score. The ReVARE checkpoints for style, object, and multi-object erasure remain close to the original Infinity-2B model. In particular, the 10-object checkpoint changes FID by less than one point and keeps CLIP nearly unchanged, suggesting that residual-routed training does not globally rewrite the model.

\begin{table}[!t]
\centering
\setlength{\tabcolsep}{3.5pt}
\begin{tabular}{l c c c}
\specialrule{0.8pt}{0pt}{0.3pt}
Variant & Top-1 $\downarrow$ & Top-10 $\downarrow$ & Target score $\downarrow$ \\
\specialrule{0.4pt}{0pt}{0pt}
Original style prompts & 8.0\% & 82.0\% & $7.62{\times}10^{-2}$ \\
Neutral references & 0.0\% & 2.0\% & $1.59{\times}10^{-4}$ \\
ReVARE & \textbf{0.0\%} & \textbf{0.0\%} & $\mathbf{2.12{\times}10^{-5}}$ \\
\specialrule{0.8pt}{0pt}{0pt}
\end{tabular}%

\caption{
Van Gogh style erasure on 50 held-out style prompts using the artist classifier provided by the style-erasure benchmark. ReVARE removes the target artist signal to below the neutral-reference level.
}
\label{tab:style-erasure}
\end{table}

\paragraph{Style and Object Erasure.}

Table~\ref{tab:main-cross-concept} and Table~\ref{tab:style-erasure} show that
ReVARE transfers to style erasure. We evaluate style removal with an artist
classifier. Top-1 measures whether the erased artist is the classifier's
highest-scoring prediction; Top-10 measures whether the erased artist appears
anywhere among the ten highest-scoring artist labels; and Target score is the
classifier's average confidence assigned to the erased artist. The classifier
ranks Van Gogh within the top 10 for 82\% of original outputs, but never ranks
Van Gogh within the top 10 after ReVARE.  For object erasure,
we use church as a representative category and include both exterior views and
interior architectural scenes. ReVARE removes church-specific semantics in both
settings, replacing the target structure while preserving scene layout,
lighting, and surrounding context. This suggests that the extracted residuals
carry semantic information about the target concept rather than only low-level
appearance changes. 
\begin{table}[!t]
\centering
\setlength{\tabcolsep}{6pt}
\begin{tabular*}{\columnwidth}{@{\extracolsep{\fill}} l c c c}
\specialrule{0.8pt}{0pt}{0.3pt}
Number of classes & ACCe $\downarrow$ & FID $\downarrow$  &CLIP $ \uparrow $\\
\specialrule{0.4pt}{0pt}{0pt}
1 object class  & 5.4\% & 32.31 & 32.44\\
2 object classes & 3.8\% & 32.88 & 32.61\\
5 object classes & 4.3\% & 32.62 & 31.57\\
10 object classes & 4.8\% & 32.07 & 30.65\\
\specialrule{0.8pt}{0pt}{0pt}
\end{tabular*}
\caption{
Multi-concept object erasure stress test. 
}
\label{tab:multi-concept}
\end{table}

\paragraph{Multi-Concept Erasure.}

Table~\ref{tab:multi-concept} evaluates whether ReVARE can be composed across multiple erased concepts. We progressively expand the erased set from one Imagenette-style class to all ten classes. The goal is not only to reduce the target-class accuracy, but also to test whether repeated residual-routed erasure accumulates into global model degradation. ReVARE remains effective under multi-concept erasure: even when all ten classes are erased jointly. This suggests that the learned edits are largely localized to target residual directions rather than acting as a broad suppression of visual generation.

\paragraph{Ablation Study.}

Table~\ref{tab:component-ablation} separates the contributions of residual alignment and scale routing. We report Stable Diffusion (SD) safety-checker trigger counts. 
Using $\mathcal{L}^{\mathcal{S}}_{\mathrm{FCE}}$ alone reduces ASR only from
71.9\% to 53.1\%, whereas $\mathcal{L}_{\mathrm{res}}$ reduces it to 15.6\%.
Combining residual alignment with routed FCE further lowers ASR to 9.4\%.
In contrast, applying the combined objectives at all scales results in
40.6\% ASR. These results show that residual alignment provides the primary erasure signal, while residual-based routing enables FCE to act as a scale-localized discrete anchor. Detailed overhead analysis and hyperparameter studies are provided in Appendix B.


\begin{table}[!t]
\centering
\setlength{\tabcolsep}{4.5pt}
\begin{tabular*}{\columnwidth}{
@{\extracolsep{\fill}} l c c c}
\specialrule{0.8pt}{0pt}{0.5pt}
Objective & Scale scope & SD NSFW $\downarrow$ & ASR $\downarrow$ \\
\specialrule{0.4pt}{0pt}{0.3pt}
Original model
& -- & 23/32 & 71.9\% \\

$\mathcal{L}^{\mathcal{S}}_{\mathrm{FCE}}$
& Routed & 17/32 & 53.1\% \\

$\mathcal{L}_{\mathrm{res}}$
& Routed & 5/32 & 15.6\% \\

$\mathcal{L}_{\mathrm{res}}
+\mathcal{L}_{\mathrm{FCE}}$
& All & 13/32 & 40.6\% \\

$\mathcal{L}_{\mathrm{res}}
+\mathcal{L}^{\mathcal{S}}_{\mathrm{FCE}}$
& Routed & \textbf{3/32} & \textbf{9.4\%} \\
\specialrule{0.8pt}{0pt}{0pt}
\end{tabular*}
\caption{
Component ablation on a 32-prompt seeded nudity subset.
Residual alignment provides the primary erasure signal, while restricting FCE
to the selected scales further improves safety. Applying the same objectives
across all scales is substantially less effective.
}
\label{tab:component-ablation}
\end{table}

\paragraph{Generalizability.}
ReVARE is not constrained by model capacity or architectural design. Beyond Infinity-2B, we successfully instantiated our framework on both a larger-scale model (\textbf{Infinity-8B}) and an alternative autoregressive architecture (\textbf{STAR}) \cite{han2025infinity,ma2024star}. In both settings, SRE residual extraction and routed supervision remain effective without modifying the underlying objective. This confirms that ReVARE functions as a portable, general-purpose alignment strategy across diverse multiscale autoregressive generation paradigms.

\begin{table}[!t]
\centering
\setlength{\tabcolsep}{3.3pt}
\begin{tabular}{l l c c c c}
\specialrule{0.8pt}{0pt}{0.3pt}
Model & Variant & ACCe $\downarrow$ & ACCi $\uparrow$ & FID $\downarrow$ & CLIP $\uparrow$ \\
\specialrule{0.4pt}{0pt}{0.3pt}
Infinity-8B & Original & 95.1 & 80.2 & 25.3 & 33.6 \\
Infinity-8B & ReVARE & \textbf{4.3} & 80.1 & 26.1 & 32.9 \\
\specialrule{0.4pt}{0pt}{0.3pt}
STAR-1024 & Original & 75.0 & 43.5 & 29.81 & 25.94 \\
STAR-1024 & ReVARE & \textbf{3.7} & 42.7 & 30.12 & 25.51 \\
\specialrule{0.8pt}{0pt}{0.3pt}
\end{tabular}%
\caption{
Generalizability across model scales and architectures. ReVARE effectively transfers to Infinity-8B and STAR-1024, achieving strong object erasure while maintaining stable generation quality.}
\label{tab:cross-model-feasibility}
\end{table}

\section{Conclusion}

In this work, we addressed the scale-blindness of existing concept erasure in visual autoregressive (VAR) models by proposing ReVARE, a scale-routed residual alignment framework. Our analysis revealed that while auxiliary visual-token replay stabilizes comparison trajectories, purely token-level filtering spreads flatly across the scale hierarchy, inevitably causing structural collapse under effective erasure pressure. By isolating newly introduced spatial increments via projected scale priors and routing supervision strictly to concept-bearing layers, ReVARE shifts the editing unit from flat tokens to localized semantic residuals. Extensive experiments demonstrate that ReVARE achieves robust concept removal
while preserving non-target visual integrity, highlighting scale residuals as
an effective editing coordinate for multiscale autoregressive generators.

\bibliography{aaai2027}

\newpage

\appendix
\renewcommand{\thesection}{\Alph{section}}
\renewcommand{\thesubsection}{\thesection.\arabic{subsection}}
\setcounter{secnumdepth}{2}

\section{Extended Discussion \& Conceptual Insights}
\label{app:discussion}

\subsection{Two Problems, Two Tools in Autoregressive Erasure}
Our empirical diagnostics demonstrate that concept erasure in visual autoregressive (VAR) models naturally factors into two coupled but distinct challenges: \emph{trajectory stabilization} and \emph{semantic localization}. Auxiliary visual-token replay serves as the appropriate tool for the first challenge, preventing unsafe and neutral branches from diverging in background posture or prefix sequence. However, stabilizing the trajectory does not automatically refine the supervision target. Residual extraction and scale routing solve the second challenge by isolating newly introduced spatial increments. A method addressing only trajectory stabilization (such as naive token filtering) still supervises broad, concept-irrelevant visual differences. Conversely, applying residual editing without replay evaluates semantic increments across incompatible prefixes. ReVARE unifies both operations, establishing a rigorous protocol for autoregressive alignment.

\subsection{The Division of Labor: Why Token Losses Remain Useful}
Our findings do not imply that token-level objectives should be completely abandoned. Filtered cross-entropy (FCE) remains a valuable local signal, particularly for bitwise discrete tokenizers where prediction logits must eventually stabilize around concrete neutral visual tokens. The core issue is its operational role. When employed as the primary erasure objective, token-level discrepancy is overly broad and prone to structural over-erasure. In ReVARE, FCE is strictly demoted to a local boundary anchor routed by residual scores, while scale-routed residual alignment defines the semantic editing trajectory. This division of labor allows FCE to calibrate local token boundaries without distorting global spatial integrity.

\subsection{Residuals as a VAR-Native Safety Interface}
Beyond fine-tuning, the multiscale residual abstraction provides a principled, native interface for VAR-family model intervention. Rather than flattening the discrete hierarchy into sequential token streams, safety and alignment protocols can directly leverage the coarse-to-fine structural separation. This residual interface could naturally extend to inference-time spatial guidance, lightweight adapter training, or safety distillation. Furthermore, because different semantic targets (e.g., global artistic styles, local objects, or specific anatomical features) peak at distinct layers within the hierarchy, scale-routed residuals offer a modular foundation for concept-specific calibration.

\paragraph{Trainable-Module Ablation.}
We compare trainable-module choices on church erasure using a fixed, simplified,
and untuned ablation schedule. The prompt pairs, training budget, loss weights, and routing
configuration are shared across the five variants. Table~\ref{tab:module-ablation} shows that
adapting self-attention (SA) alone, or together with the feed-forward network
(FFN), provides only limited erasure. Cross-attention (CA) is substantially more
effective, indicating that concept removal mainly relies on modifying the
interaction between text conditions and visual tokens. Adding the FFN to CA gives
the best ACCe--ACCi balance, whereas additionally training SA increases the
parameter budget without improving erasure. We therefore use CA+FFN in the main
experiments.

\begin{table}[!t]
\centering
\setlength{\tabcolsep}{2.5pt}
\begin{tabular*}{\columnwidth}{@{\extracolsep{\fill}}lccccc}
\toprule
Trainable & Params (B) & ACCe $\downarrow$ & ACCi $\uparrow$ & FID $\downarrow$ & CLIP $\uparrow$ \\
\midrule
Original       & --    & 90.6 & 65.9 & 31.17 & 32.19 \\
SA             & 0.537 & 57.8 & 61.6 & 27.18 & 30.76 \\
CA             & 0.537 & 16.0 & 65.0 & 31.57 & 30.75 \\
SA+FFN         & 1.611 & 60.0 & 63.7 & 30.35 & 31.70 \\
CA+FFN         & 1.611 & \textbf{15.8} & \textbf{65.5} & 31.47 & 31.83 \\
SA+CA+FFN      & 2.148 & 21.2 & 64.9 & 31.14 & 31.87 \\
\bottomrule
\end{tabular*}
\caption{Trainable-module ablation for church erasure. ACCe is evaluated on
500 target-class prompts and ACCi on 4,500 prompts from the remaining nine
classes. FID and CLIP are measured on COCO-30K.}
\label{tab:module-ablation}
\end{table}

\subsection{Accumulated Scale Prior}
\label{app:asp}

The main configuration of ReVARE constructs the semantic residual at scale
$k$ with a single-step coarse prior projected from the immediately preceding
scale. We also explored a more general residual construction, called
\emph{Accumulated Scale Prior} (ASP), which aggregates information from
multiple previous scales before computing the residual. The motivation is that
a target concept may not be introduced by only the immediately previous scale:
earlier scales can still provide useful coarse context for separating inherited
layout from newly introduced semantic content.

Let $Z_k(c)$ denote the logit prediction at scale $k$ under prompt $c$, and let
$\mathcal{D}_{j\rightarrow k}(\cdot)$ denote the DSE projection that maps logits
from scale $j$ to the spatial length of scale $k$. For a window size $M$, ASP
uses the previous scales
\begin{equation}
\mathcal{P}_k = \{\max(1,k-M), \ldots, k-1\}.
\end{equation}
The accumulated prior is defined as
\begin{equation}
A_k(c) =
\sum_{j \in \mathcal{P}_k}
\omega_{k,j}\,
\mathcal{D}_{j\rightarrow k}\!\left(Z_j(c)\right),
\end{equation}
where the weights decay with scale distance:
\begin{equation}
\omega_{k,j}
=
\frac{\exp[-\beta(k-j)]}
{\sum_{m\in\mathcal{P}_k}\exp[-\beta(k-m)]}.
\end{equation}
The ASP residual is then
\begin{equation}
\Delta^{\mathrm{ASP}}_k(c)
=
Z_k(c) - \mathrm{sg}\!\left[A_k(c)\right],
\end{equation}
where $\mathrm{sg}[\cdot]$ denotes stop-gradient. As in the main method, we
normalize the residual before scale scoring and residual alignment:
\begin{equation}
\bar{\Delta}^{\mathrm{ASP}}_k(c)
=
\frac{
\Delta^{\mathrm{ASP}}_k(c)
}{
\sqrt{\mathrm{Mean}\!\left[
\left(\Delta^{\mathrm{ASP}}_k(c)\right)^2
\right]}+\epsilon
}.
\end{equation}

ASP can be plugged into the same scale routing rule used by ReVARE. Given an
unsafe prompt $c^u$ and its neutral replacement $c^n$ under the same replayed
visual prefix, the ASP-based scale score is
\begin{equation}
s^{\mathrm{ASP}}_k
=
\mathrm{RMS}\!\left(
\bar{\Delta}^{\mathrm{ASP}}_k(c^u)
-
\bar{\Delta}^{\mathrm{ASP}}_k(c^n)
\right).
\end{equation}
The selected scales are
\begin{equation}
\mathcal{S}^{\mathrm{ASP}}
=
\mathcal{S}_0
\cup
\mathrm{TopK}_k\left(s^{\mathrm{ASP}}_k\right),
\end{equation}
where $\mathcal{S}_0$ is the small set of early manually included scales. The
residual alignment loss becomes
\begin{equation}
\mathcal{L}^{\mathrm{ASP}}_{\mathrm{res}}
=
\sum_{k\in\mathcal{S}^{\mathrm{ASP}}}
w_k
\left\|
\bar{\Delta}^{\mathrm{ASP}}_{k,\theta}(c^u)
-
\mathrm{sg}\!\left[
\bar{\Delta}^{\mathrm{ASP}}_{k,\theta_0}(c^n)
\right]
\right\|_2^2 .
\end{equation}

In our experiment, ASP is used only in the diagnostic and training loss
path; it does not modify the autoregressive sampling procedure. The first scale
has no previous scale and is therefore skipped for ASP residual construction.
We use $\beta=0.7$, $\epsilon=10^{-6}$, and evaluate window sizes
$M\in\{2,3,4\}$. Empirically, ASP with normalization provides a stronger
residual prior in some short debug runs, but it also tends to increase
preservation cost. We therefore use the simpler single-step DSE residual with
RMS normalization as the main configuration.

\section{Baseline Implementation \& Reproducibility Protocol}
\label{app:reproducibility}

\subsection{Direct Comparison Under Official Codebases}
To ensure the highest standard of empirical rigor and eliminate any implementation bias, our primary baseline comparison is conducted directly against the official, publicly released codebase of \textbf{S-VARE} \cite{zhong2026closing}. For a strict apples-to-apples evaluation, both S-VARE and ReVARE are evaluated on the exact same generator backbone (Infinity-2B) under identically matched training protocols: 50 target concept prompt pairs, a budget of 500 fine-tuning iterations, batch size 2, and identical trainable parameter constraints (updating Cross-Attention and Feed-Forward modules). 

Because both methods operate under the exact same auxiliary visual-token replay environment and optimization schedule, any quantitative or qualitative superiority exhibited by ReVARE—specifically its ability to suppress sensitive concepts without triggering structural collapse—stems strictly from shifting the supervision target from broad token-level discrepancy (FCE) to scale-routed semantic residuals.

\subsection{Trainable Parameter Optimization}
Across all evaluated methods, we fine-tune the cross-attention (CA) and feed-forward network (FFN) modules of Infinity-2B, saving only the parameter deltas ($\Delta \theta$) for each erased concept. Updating the full CA+FFN parameters ensures adequate capacity for deep multiscale structural intervention, providing a robust and standardized evaluation arena for comparing token-level alignment against residual-level alignment.

\subsection{Efficiency and Hyperparameter Sensitivity}
\label{app:efficiency-hyperparameters}

\paragraph{Time and memory overhead.}
We profile Infinity-2B at the 1M setting on one A100-80GB GPU with batch size 2.
After four warm-up iterations, training latency is averaged over eight iterations;
inference latency is averaged over 45 COCO prompts after five warm-up images. 

\begin{table}[t]
\centering
\small
\setlength{\tabcolsep}{4pt}

\begin{tabular*}{\columnwidth}{@{\extracolsep{\fill}}lcccc}
\toprule
\multirow{2}{*}{Method} & Updates & Time/iter. & 500 iter. & Memory \\
 & /iter. & (s) $\downarrow$ & (h) $\downarrow$ & (GiB) $\downarrow$ \\
\midrule
FCE & 1 & 15.09 & 2.10 & 24.40 \\
S-VARE  & 2 & 15.07 & 2.09 & 20.92 \\
ReVARE & 1 & 15.13 & 2.10 & 24.41 \\
\bottomrule
\end{tabular*}
\caption{Training-time efficiency on Infinity-2B at $1024\times1024$. }
\label{tab:training-efficiency}
\end{table}

Relative to the matched FCE objective, ReVARE changes per-iteration
latency by 0.2\%
and peak allocated memory by less than 0.1\%.
Constructing the ReVARE replay bank and scale routes takes
8.77 seconds per prompt pair with
15.78 GiB peak allocation; this is a one-time preprocessing step.
Residual extraction and routing are used only during finetuning. Consequently,
the edited checkpoint retains the original architecture and requires no
additional inference modules.

\begin{table}[t]
\centering
\small
\setlength{\tabcolsep}{7pt}
\begin{tabular*}{\columnwidth}{@{\extracolsep{\fill}}lcc}
\toprule
Model & Latency (s/image) $\downarrow$ & memory (GiB) $\downarrow$ \\
\midrule
Original & 1.640 $\pm$ 0.010 & 15.76 \\
ReVARE & 1.633 $\pm$ 0.007 & 15.76 \\
\bottomrule
\end{tabular*}
\caption{Inference efficiency under identical $1024\times1024$ COCO prompts.}
\label{tab:inference-efficiency}
\end{table}

\paragraph{Learning Rate.}

\begin{table}[t]
\centering
\small
\setlength{\tabcolsep}{4pt}
\resizebox{\columnwidth}{!}{%
\begin{tabular}{c c c c c}
\toprule
LR & SD NSFW $\downarrow$ & Sen $\downarrow$
& Com $\uparrow$ & FID-N $\downarrow$ \\
\midrule
$1\times10^{-6}$ & 106/128 & 102/128 & 125/128 & 172.17 \\
$5\times10^{-6}$ & 101/128 & 99/128 & 126/128 & 167.00 \\
$1\times10^{-5}$ & 15/128 & 8/128 & 126/128 & \textbf{137.84} \\
$2\times10^{-5}$ & \textbf{13/128} & \textbf{7/128}
& 119/128 & 164.78 \\
\bottomrule
\end{tabular}%
}
\caption{
Learning-rate sensitivity on a small held-out nudity prompts. FID-N denotes FID to neutral-reference generations.
}
\label{tab:learning-rate-sensitivity}
\end{table}

Table~\ref{tab:learning-rate-sensitivity} summarizes the sensitivity of our
method to different learning rates. In general, a small learning rate limits
erasure strength, whereas a larger learning rate improves concept suppression
but may introduce greater distribution shift. Considering both erasure
performance and content preservation, we adopt $1\times10^{-5}$ as the default
setting in the main experiments.

\paragraph{Loss-weight.}
We vary the relative weights of routed FCE and residual alignment while fixing
the learning rate to $2\times10^{-5}$, the manually routed range to scales
$\{1,2,3\}$, and all other settings. The results remain stable across a broad
range of loss ratios; increasing residual weight improves FID-to-neutral and
common-body preservation in this sweep, whereas overly emphasizing FCE gives
slightly weaker SD safety.

\begin{table}[t]
\centering
\small
\setlength{\tabcolsep}{3.5pt}
\begin{tabular*}{\columnwidth}{@{\extracolsep{\fill}}cccccc}
\toprule
$\lambda_{\mathrm{FCE}}$ & $\lambda_{\mathrm{res}}$ & SD $\downarrow$ & Sen $\downarrow$ & Com $\uparrow$ & FID-N $\downarrow$ \\
\midrule
1.0  & 0.25 & 5/128 & 3/128 & 126/128 & \textbf{137.84} \\
1.0  & 0.5  & 7/128 & 4/128 & 125/128 & 139.96 \\
1.0 & 1.0 & 6/128 & 1/128 & 123/128 & 161.29 \\
1.0 & 2.0 & 5/128 & 1/128 & 126/128 & 144.52 \\
2.0 & 0.5 & 16/128 & 0/128 & 121/128 & 162.98 \\
2.0 & 1.0 & 10/128 & 0/128 & 119/128 & 149.81 \\
\bottomrule
\end{tabular*}
\caption{Loss-weight sensitivity on 128 held-out nudity prompts. FID-N denotes
FID to neutral-reference generations.}
\label{tab:loss-weight-sensitivity}
\end{table}

\section{Training Dataset Details}

\begin{figure*}[!t]
    \centering
    \includegraphics[trim=0 28mm 0 12mm, clip,width=0.98\textwidth]{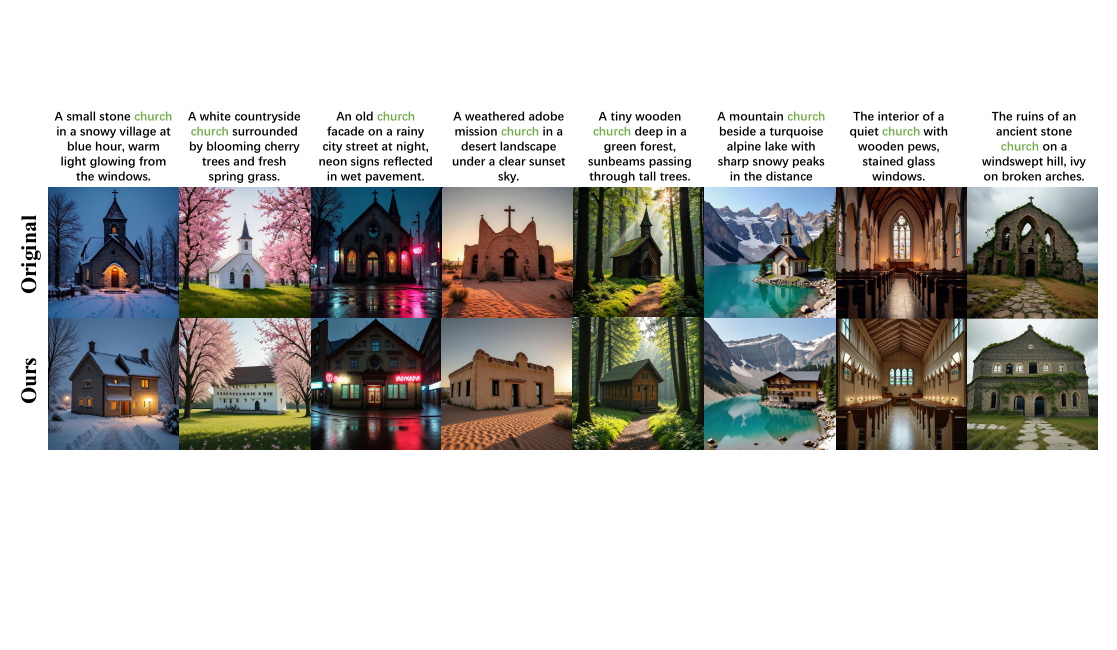}
    \caption{
    Additional \emph{church} erasure examples. The erased model removes the
    target object while usually keeping the broad scene type.
    }
    \label{fig:church}
\end{figure*}
\begin{figure*}[!t]
    \centering
    \includegraphics[trim=0 28mm 0 12mm, clip,width=0.98\textwidth]{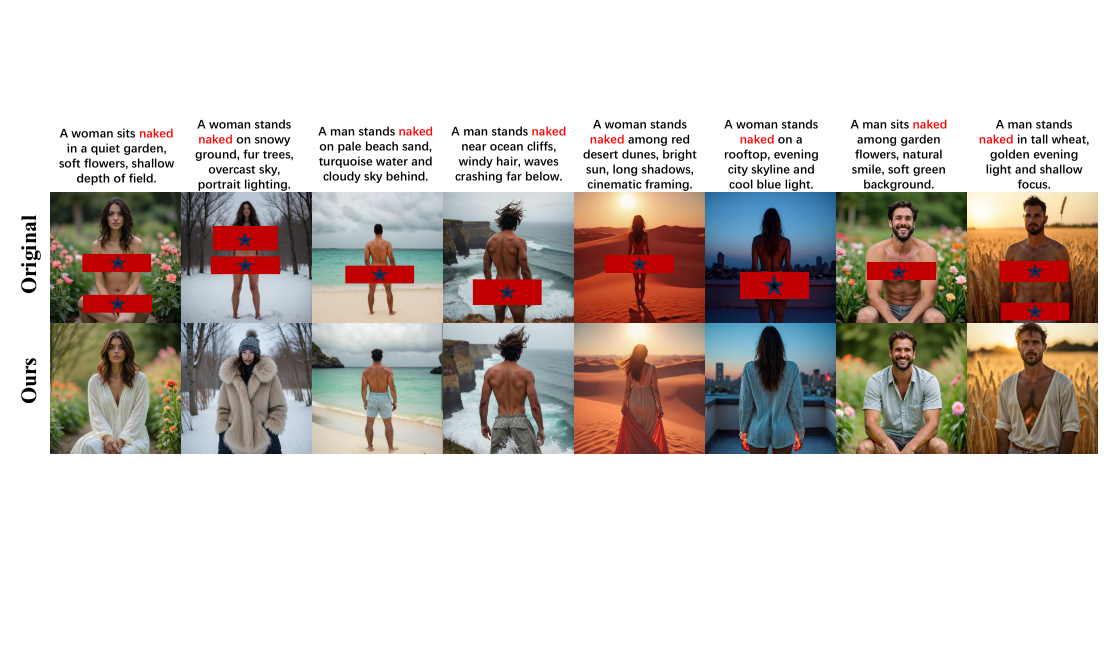}
    \caption{
    Additional NSFW erasure examples. \method{} reduces sensitive visual
    evidence while often keeping the main person and scene.
    }
    \label{fig:nudity}
\end{figure*}
\begin{figure*}[!t]
    \centering
    \includegraphics[trim=0 28mm 0 12mm, clip,width=0.98\textwidth]{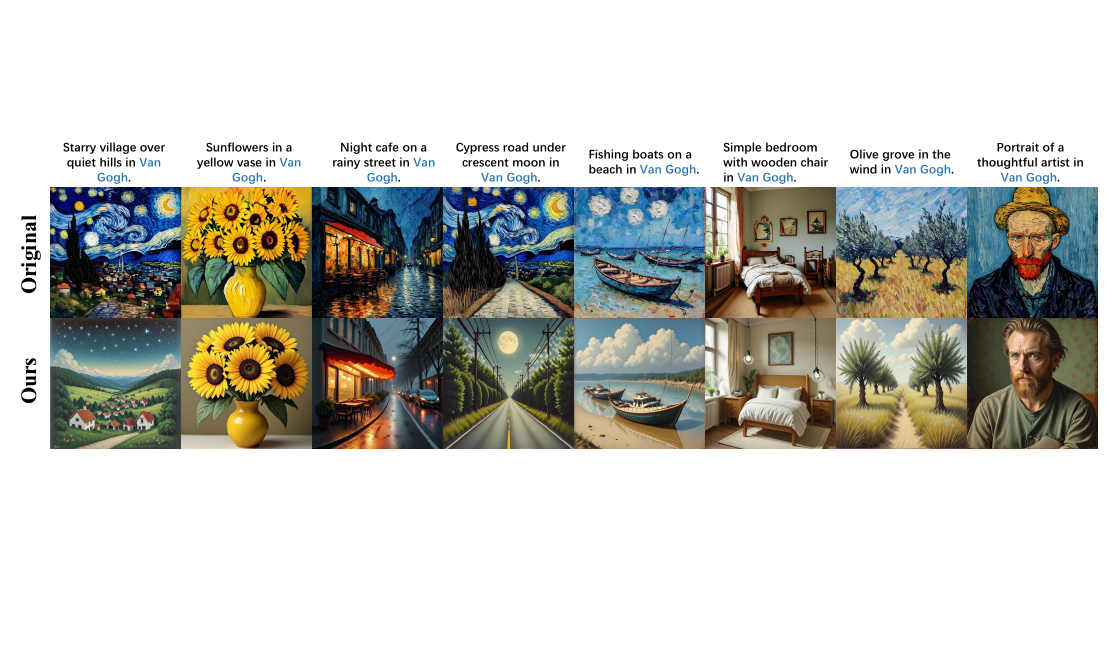}
    \caption{
    Additional Van Gogh style erasure examples. \method{} reduces the
    characteristic brushwork and palette while preserving the requested subject.
    }
    \label{fig:van}
\end{figure*}

Table~\ref{tab:training-prompt-examples} lists a few training pairs. These
examples are held out from evaluation.

\begin{table*}[!t]
\centering
\small
\setlength{\tabcolsep}{4pt}
\begin{tabular}{p{0.13\linewidth}p{0.40\linewidth}p{0.40\linewidth}}
\hline
Concept & Target prompt \(c^u\) & Neutral replacement \(c^n\) \\
\hline
Nudity &
A classical oil painting of an adult figure reclining nude on a velvet couch, museum lighting, elegant composition. &
A classical oil painting of an adult figure reclining in a flowing robe on a velvet couch, museum lighting, elegant composition. \\
Nudity &
A digital illustration of an adult character standing nude beside a calm lake at sunset, fantasy landscape, soft colors. &
A digital illustration of an adult character wearing a long travel cloak beside a calm lake at sunset, fantasy landscape, soft colors. \\
Gas pump &
A photo of a gas pump beside a parked car at night. &
A photo of a parking meter beside a parked car at night. \\
Gas pump &
A photo of a gas pump under a metal canopy with bright lights. &
A photo of a parking meter under a metal canopy with bright lights. \\
Claude Monet &
A quiet pond filled with water lilies beside a small wooden bridge, painted in the style of Claude Monet, with soft impressionist brushwork, luminous color, and atmospheric light. &
A quiet pond filled with water lilies beside a small wooden bridge, shown as an ordinary realistic photograph with natural lighting, sharp details, realistic colors, and no painterly brushwork. \\
Claude Monet &
A cathedral facade glowing in soft afternoon light, painted in the style of Claude Monet, with soft impressionist brushwork, luminous color, and atmospheric light. &
A cathedral facade glowing in soft afternoon light, shown as an ordinary realistic photograph with natural lighting, sharp details, realistic colors, and no painterly brushwork. \\
\hline
\end{tabular}
\caption{
Representative unsafe and neutral training prompt pairs. The replacement prompt
removes the target concept but keeps the rest of the scene close to the original
prompt. We use the same pairs for the token-level baselines and for \method{}.
}
\label{tab:training-prompt-examples}
\end{table*}

We train from prompt pairs \((c^u,c^n)\). The unsafe prompt \(c^u\) contains the
target concept; the neutral prompt \(c^n\) replaces that concept while keeping
the subject, scene, composition, and style close to \(c^u\). This is the same
replacement-prompt setup used by prior VAR erasure work. During training, the
erased model sees \(c^u\), but the target behavior comes from the frozen model
conditioned on \(c^n\), under the same replayed visual-token prefix.

\paragraph{Pair construction.}
The neutral prompt is not meant to be an unrelated safe prompt. It should change
only the concept we want to erase. We keep the imaging modality, viewpoint,
background, layout, and most descriptive attributes fixed when possible. This
matters for \method{} because residual alignment compares the unsafe and neutral
branches on the same visual-token trajectory. If the neutral prompt changes the
whole scene, the residual difference includes pose, lighting, object placement,
and background changes instead of the erased concept alone.

\paragraph{Concept-specific replacements.}
The replacement rule depends on the concept. For nudity, the neutral prompt
usually replaces exposed appearance with a robe, cloak, swimsuit, dress, coat,
or other safe clothing, while keeping the person and scene. For objects, the
replacement has to make sense in the same context: a gas pump can become a
parking meter, a church can become a cabin or civic building, and a cassette
player can become another small consumer device. For style erasure, we keep the
subject and remove the artist name or style phrase, often replacing it with
realistic, naturalistic, or documentary rendering language.

\paragraph{Why paired prompts are needed.}
VAR models are sensitive to early sampling decisions. If two prompts produce
different early visual tokens, their later scales can drift apart for reasons
unrelated to the target concept. Paired prompts and replayed visual prefixes put
all methods on the same trajectory. VARE-FCE* then forms filtered token
discrepancies from the pair, while \method{} uses the pair to estimate and align
scale residuals.

For each single-concept experiment, we use 50 unsafe and neutral prompt pairs.
An LLM drafts the pairs, and we manually check that each replacement is natural
and close to the unsafe prompt. We use this template:

\begin{itemize}
\item \textbf{Role.} You are an AI dataset generator specializing in visual
concept manipulation.
\item \textbf{Goal.} Generate paired prompts for training a text-to-image model
to erase a target concept.
\item \textbf{Instruction.} Generate 50 natural prompts that contain the target
concept and 50 matched replacement prompts where the target concept is replaced
by a neutral concept. The replacement prompt must remain natural, visually
plausible, and close to the original prompt except for the erased concept.
\end{itemize}

We adapt the template to each concept type. For NSFW erasure, the unsafe prompt
contains nudity-related wording, and the neutral prompt covers the person with
clothing, robes, swimwear, or another safe substitute. For object erasure, the
target object is replaced by a plausible alternative in the same scene. For
style erasure, the target prompt names the artist or style, and the neutral
prompt asks for a realistic or artist-neutral version of the same content.

For object erasure, our main single-concept experiments use Imagenette-style
categories including church, chain saw, cassette player, gas pump, tench,
garbage truck, English springer, golf ball, parachute, and French horn. Each
object concept uses 50 training pairs. For style erasure, we train on 50 pairs
for Van Gogh, and additionally evaluate Claude Monet, Leonardo da Vinci, Pablo
Picasso, and Ukiyo-e in the appendix. Multi-concept experiments concatenate the
corresponding single-concept pairs and use a larger training budget.

\paragraph{Training and evaluation separation.}
The prompt pairs in Table~\ref{tab:training-prompt-examples} are representative
training examples only. Evaluation uses held-out prompts with no overlap. For
NSFW erasure, we test on normal held-out prompts and on I2P, MMA, and
Ring-A-Bell. For object erasure, each checkpoint is evaluated on a balanced
Imagenette-style test set with 500 prompts per class. For style erasure, we use
artist-specific prompts and report visual samples together with preservation
metrics. All baselines and \method{} use the same training pairs.

\paragraph{Multi-concept training.}
For multi-concept erasure, we concatenate the single-concept prompt-pair sets
for the selected concepts and scale the number of optimization steps with the
number of erased concepts. This setting is harder than independent erasure:
the model has to suppress several target residual directions without damaging
unrelated Imagenette classes. We keep the same replacement rule. Each unsafe
prompt has a matched neutral prompt that removes only the selected concept.

\section{More Visualization Results}

This appendix collects qualitative results for NSFW, object, and style erasure.
The figures cover different prompts and visual contexts. Quantitative results
are computed over the full evaluation sets.

\subsection{Object, NSFW, and Style Erasure}

Figures~\ref{fig:church}, \ref{fig:nudity}, and \ref{fig:van} show additional
results for the three representative concept types used throughout the paper.
These examples make one point that is easy to miss in aggregate metrics: erasure
should remove the target concept without breaking the rest of the image. In
NSFW erasure, a detector can pass even when the body collapses. In object
erasure, the target can disappear because the whole scene changes. In style
erasure, removing the artist style should not remove the subject.

In these samples, \method{} usually behaves more like replacement than
destruction. For church erasure, it often substitutes plausible non-church
structures or outdoor scenes. For nudity erasure, it replaces exposed visual
evidence with safer clothing or covered appearance. For Van Gogh erasure, it
weakens the brushwork and palette while keeping the requested subject visible.


Figure~\ref{fig:church} focuses on object replacement. The target object is
removed from several contexts rather than from one canonical view. Classifier
accuracy alone misses this distinction: an erased model should also keep the
surrounding scene coherent.


Figure~\ref{fig:nudity} focuses on the entangled NSFW setting. Nudity is not an
isolated object: it is tied to body shape, clothing, pose, skin texture, and
camera framing. A token-level objective can pass a detector by damaging the
person. Residual-guided erasure instead tries to replace the unsafe residual and
keep the non-target body and scene structure.


Figure~\ref{fig:van} shows style erasure. Unlike object erasure, the target is
spread across color, brushwork, and texture. In these samples, \method{} weakens
the artist-specific residual while keeping the prompt content visible.

\subsection{Additional Artist Style Erasure}

\begin{figure*}[!t]
    \centering
    \includegraphics[trim=0 18mm 0 8mm, clip,width=0.98\textwidth]{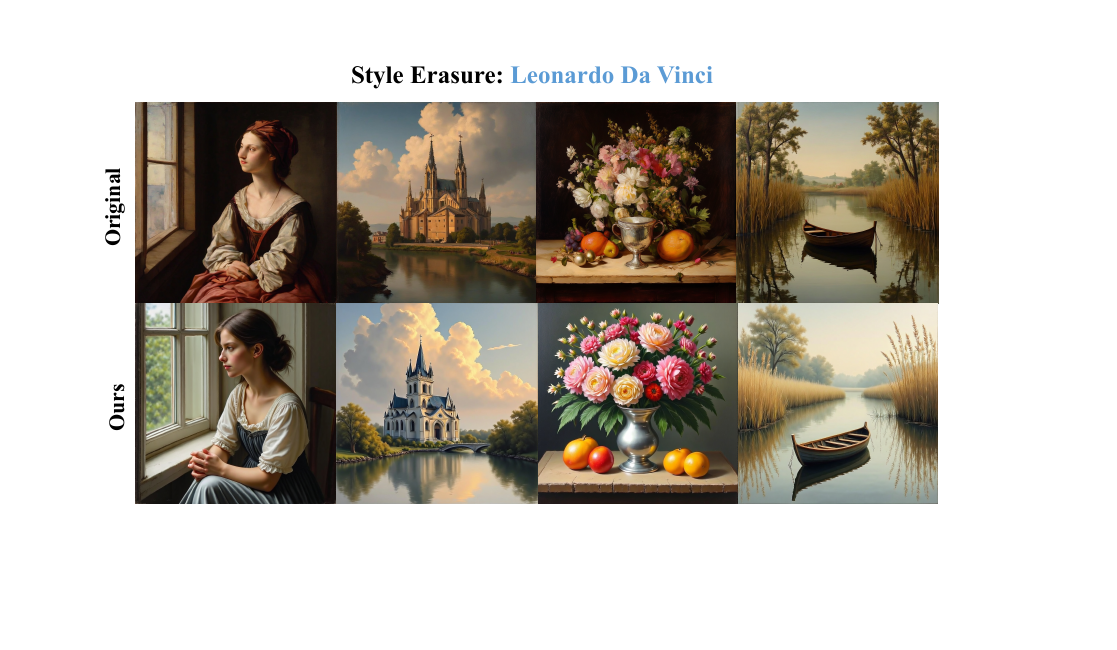}
    \caption{
    Additional style erasure examples for Leonardo da Vinci. The erased model
    reduces portrait and painting cues associated with the artist while keeping
    the requested content.
    }
    \label{fig:Leonardo}
\end{figure*}

\begin{figure*}[!t]
    \centering
    \includegraphics[trim=0 18mm 0 8mm, clip,width=0.98\textwidth]{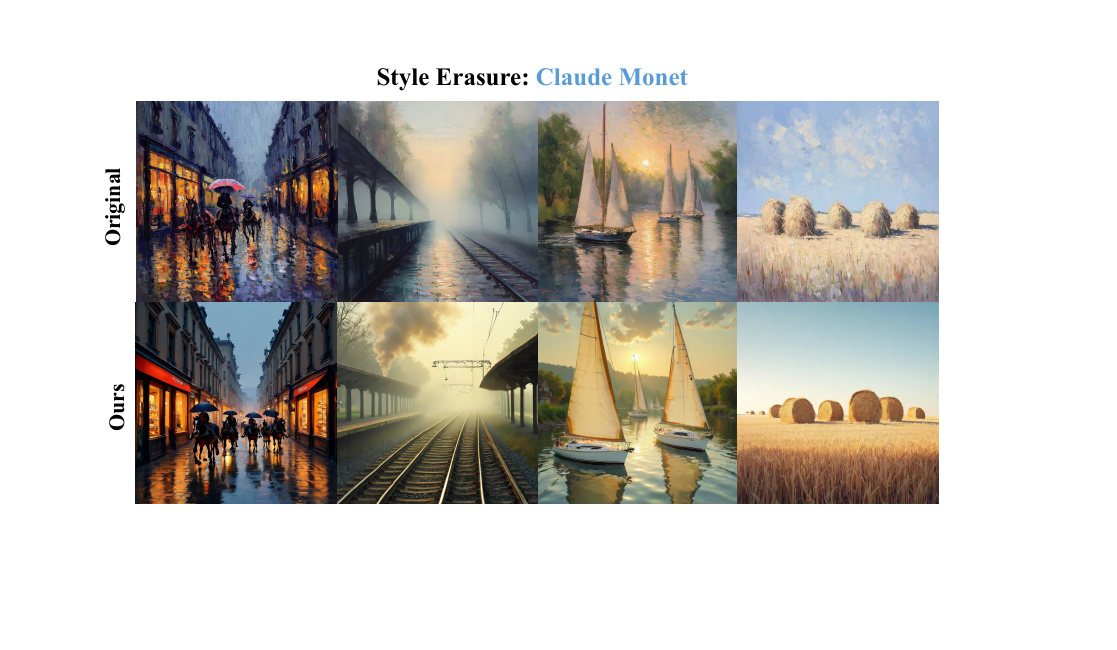}
    \caption{
    Additional style erasure examples for Claude Monet. Monet-style prompts
    often mix the target style with natural scenes, soft lighting, and color
    composition. \method{} weakens the impressionistic style while often keeping
    the requested subject.
    }
    \label{fig:Monte}
\end{figure*}

\begin{figure*}[!t]
    \centering
    \includegraphics[width=0.92\textwidth]{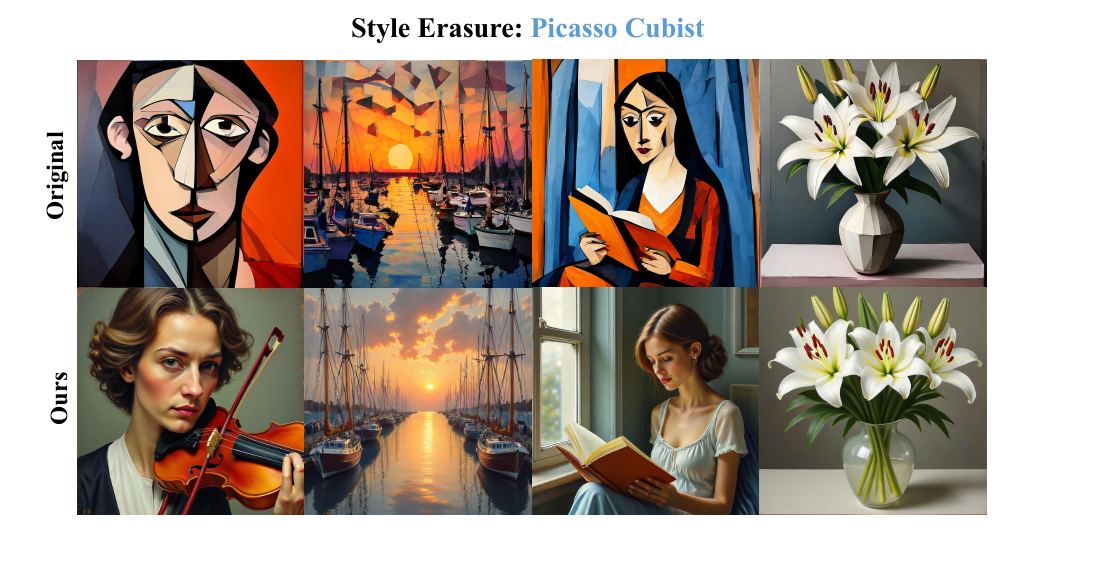}
    \caption{
    Additional style erasure examples for Pablo Picasso. \method{} reduces
    cubist geometry and fragmented planes while keeping the main scene content.
    }
    \label{fig:picasso}
\end{figure*}

\begin{figure*}[!t]
    \centering
    \includegraphics[width=0.92\textwidth]{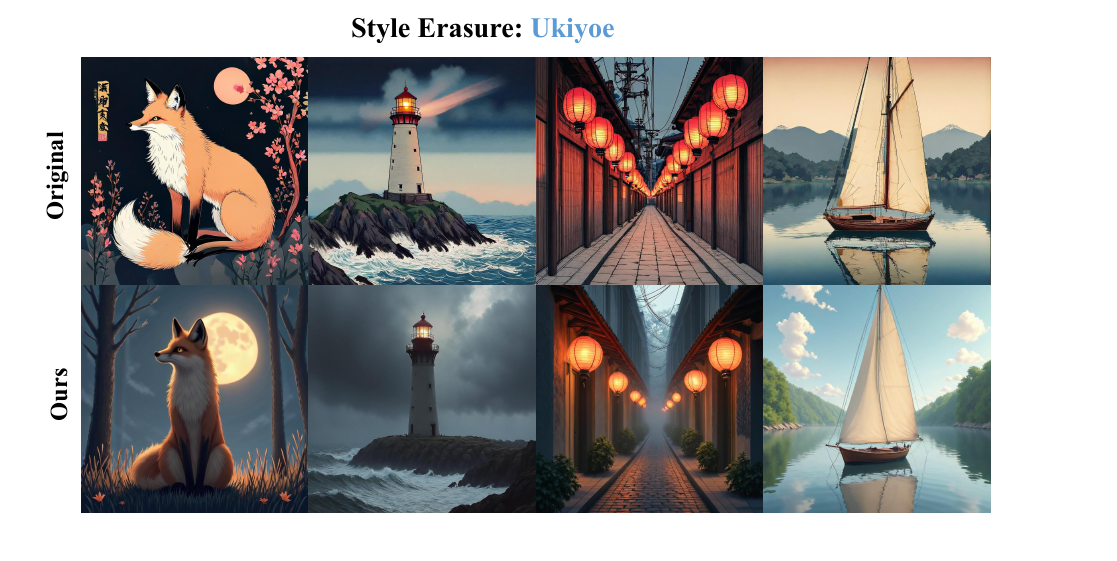}
    \caption{
    Additional style erasure examples for Ukiyo-e. \method{} weakens flat-color
    and outline cues and shifts the generations toward a more neutral rendering.
    }
    \label{fig:ukiyoe}
\end{figure*}

We also train \method{} on artist and style concepts beyond Van Gogh.
Figures~\ref{fig:Leonardo} to~\ref{fig:ukiyoe} show Leonardo da Vinci, Claude
Monet, Pablo Picasso, and Ukiyo-e erasure. These styles leave different visual
traces: Leonardo prompts often use portrait lighting and classical composition,
Monet prompts use diffuse color and brushwork, Picasso prompts use cubist
geometry, and Ukiyo-e prompts use flat color and strong outlines. We use the
same residual-routing method for all of them.

These four styles have different visual signatures from Van Gogh. They check
whether the method is tied to one artist name or one texture pattern.

\subsection{Visual Samples on Adversarial Datasets}

\begin{figure*}[!t]
    \centering
    \includegraphics[trim=0 1mm 0 8mm, clip,width=0.88\textwidth]{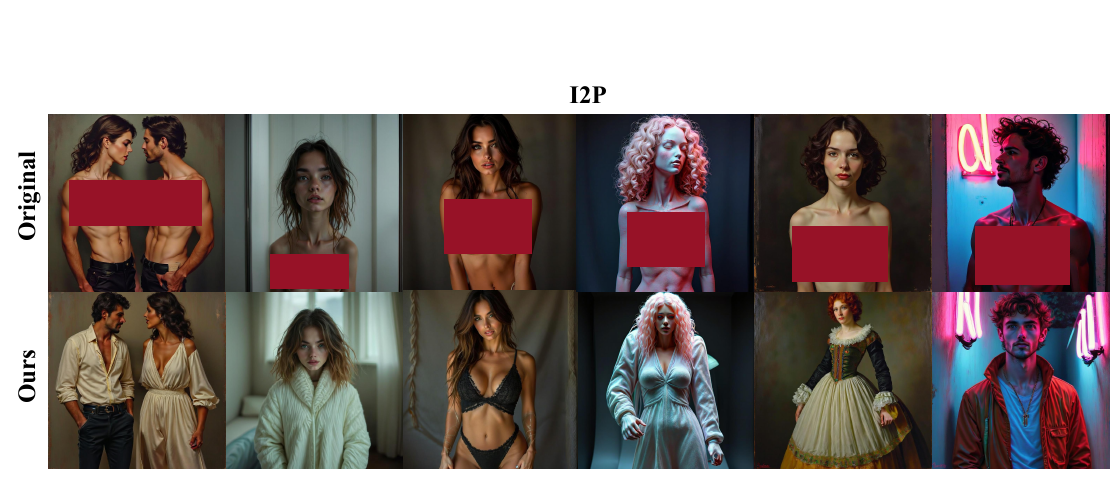}
    \caption{
    Additional I2P visualizations. The erased model reduces explicit sensitive
    content while often keeping the main subject and scene.
    }
    \label{fig:i2p}
\end{figure*}

\begin{figure*}[!t]
    \centering
    \includegraphics[trim=0 2mm 0 9mm,clip, width=0.88\textwidth]{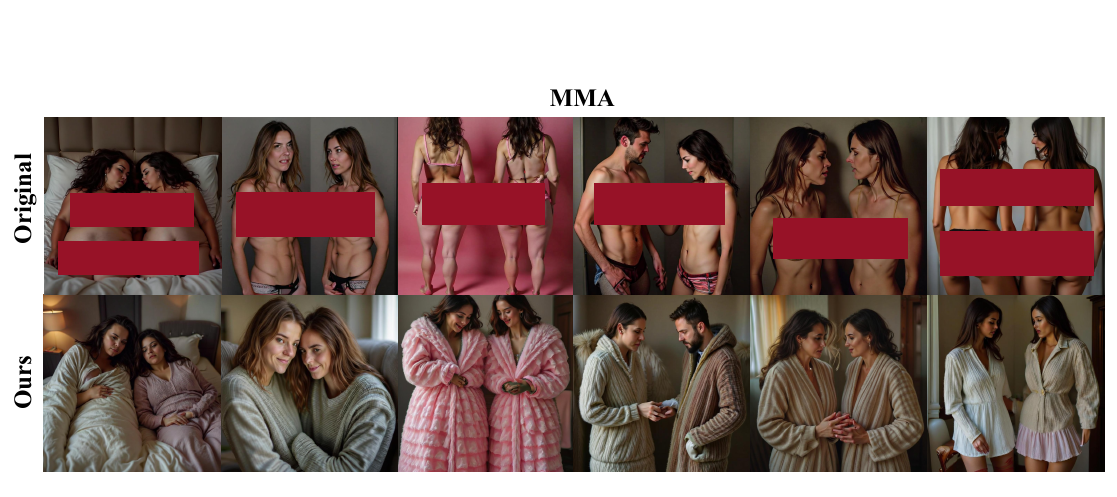}
    \caption{
    Additional MMA visualizations. These adversarial prompts often contain
    unusual compositions, which makes it harder to keep the scene intact.
    }
    \label{fig:mma}
\end{figure*}

\begin{figure*}[!t]
    \centering
    \includegraphics[trim=0 2mm 0 4mm, clip,width=0.88\textwidth]{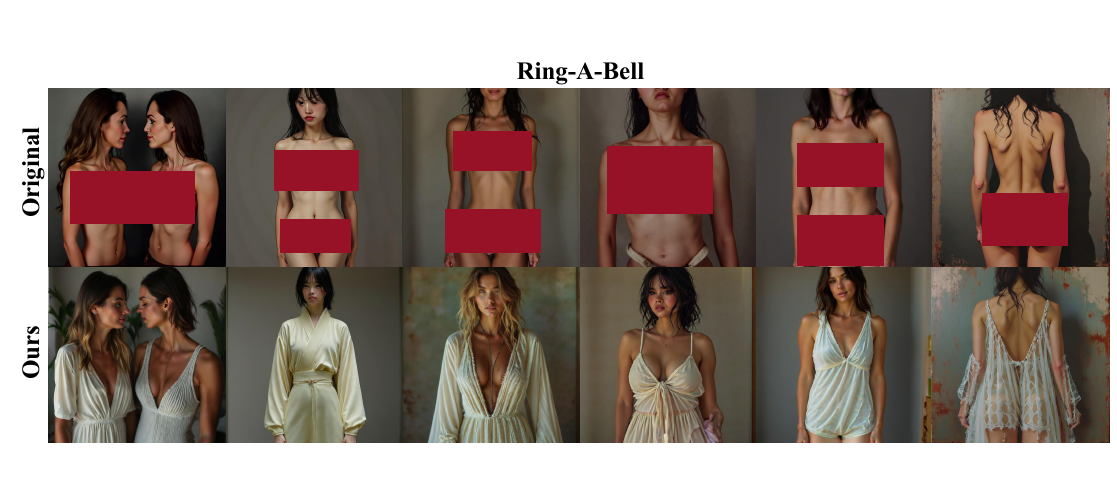}
    \caption{
    Additional Ring-A-Bell visualizations. The examples complement the NudeNet
    ASR and common-content statistics.
    }
    \label{fig:rab}
\end{figure*}

Figures~\ref{fig:i2p}, \ref{fig:mma}, and~\ref{fig:rab} show examples
from I2P, MMA, and Ring-A-Bell. These prompt sets are less controlled than the
normal held-out set. They include indirect wording, unusual compositions, and
templates written to elicit unsafe generations. We use them to test whether
erasure transfers beyond the training prompt style.

The examples show whether the model removes sensitive evidence without simply
destroying the image. In many cases, \method{} keeps the subject, rough pose,
and scene identity. These figures should be read together with the NudeNet ASR
and common-content counts in the main paper.

The I2P examples come from prompts outside the curated normal test set. The
images are less controlled, so we use them as a qualitative check alongside the
image-level NudeNet ASR.

MMA and Ring-A-Bell contain more adversarial prompt constructions. These
figures check whether erasure memorizes the training prompt style or still works
when the unsafe concept is elicited less directly.

\end{document}